%% file: main.tex
\documentclass[letterpaper,twocolumn,10pt]{article}
\PassOptionsToPackage{hyperfootnotes=false}{hyperref}
\usepackage{usenix2019_v3}
\usepackage{amsmath,amssymb}
\usepackage{algorithm}
\usepackage{algpseudocode}
\usepackage{graphicx}
\usepackage{booktabs}
\usepackage[font=footnotesize,labelfont=rm,labelformat=simple,skip=2pt]{subcaption}
\AtBeginDocument{%
  \setlength{\abovedisplayskip}{5.5pt plus 2pt minus 1pt}%
  \setlength{\belowdisplayskip}{5.5pt plus 2pt minus 1pt}%
  \setlength{\abovedisplayshortskip}{3pt plus 1pt}%
  \setlength{\belowdisplayshortskip}{4pt plus 1pt}%
}
\makeatletter
\renewcommand\section{\@startsection{section}{1}{\z@}%
  {-2.1ex \@plus-0.4ex \@minus-0.2ex}{0.9ex \@plus0.2ex}{\reset@font\large\bf}}
\renewcommand\subsection{\@startsection{subsection}{2}{\z@}%
  {-1.7ex \@plus-0.3ex \@minus-0.2ex}{0.6ex \@plus0.15ex}{\fontsize{11}{12.5}\selectfont\bfseries}}
\renewcommand\paragraph{\@startsection{paragraph}{4}{\z@}%
  {1.05ex \@plus0.25ex \@minus0.15ex}{-0.7em}{\normalfont\normalsize\bfseries}}
\makeatother

\graphicspath{{figures/}}
\newcommand{\systemname}{CoRoll}
\hypersetup{
  hidelinks,
  pdftitle={\systemname: Fast and Memory-Efficient Mixed-Version Rollout for Asynchronous RL Post-Training},
  pdfauthor={Zhiqiang Tan, Sijie Wang, Wenxiang Lin, Shaohuai Shi},
  pdfkeywords={}
}

\title{\Large\bfseries \systemname: Fast and Memory-Efficient Mixed-Version Rollout\\
for Asynchronous RL Post-Training}
\author{%
  {\normalfont Zhiqiang Tan \quad Sijie Wang \quad Wenxiang Lin \quad
    Shaohuai Shi\thanks{Corresponding author.}}\\[2pt]
  {\normalfont Harbin Institute of Technology, Shenzhen}\\[2pt]
  {\footnotesize\normalfont\ttfamily
    \href{mailto:tanzhiqiang@stu.hit.edu.cn}{tanzhiqiang@stu.hit.edu.cn} \quad
    \href{mailto:sijiewang@stu.hit.edu.cn}{sijiewang@stu.hit.edu.cn} \quad
    \href{mailto:wenxianglin@stu.hit.edu.cn}{wenxianglin@stu.hit.edu.cn} \quad
    \href{mailto:shaohuais@hit.edu.cn}{shaohuais@hit.edu.cn}}%
}
\date{}

\begin{document}
\maketitle

\begin{abstract}

Reinforcement learning (RL) post-training alternates between generating
response trajectories during rollout and updating policy weights from completed
trajectories. In asynchronous RL, new policy versions arrive while long-tailed
trajectories from older versions are still decoding in shrinking batches.
Because LLM serving engines bind each rollout instance to one policy version at
a time, new-version requests cannot fill these idle batch slots, forcing
existing systems either to interrupt unfinished trajectories and rebuild their
KV caches or to isolate versions on separate instances. Yet policy consistency
is required per trajectory, not per rollout instance.

We present \systemname{}, an asynchronous RL system that batches trajectories
from multiple policy versions while keeping each on its bound policy.
\systemname{} builds on the observation that consecutive RL policies in our
workloads differ in less than 1\% of their BF16 weight bytes. Each instance
stores its oldest active policy as a dense anchor and chains sparse BF16
updates across newer versions for exact reconstruction. Stage-aware kernels
patch weights in place during prefill and fuse sparse reconstruction into
shared-memory decode GEMMs to share anchor-tile reads across versions, while a
version-aware scheduler consolidates stragglers and live-migrates KV caches.
Across math and coding workloads on 2B--8B models and 8--64 GPUs,
\systemname{} achieves up to 2.90$\times$ and 2.53$\times$ higher throughput
than Laminar and PSRL, respectively, and reaches partial rollout's peak reward
in 24\% less wall-clock time without mid-trajectory policy switches.
\end{abstract}

\section{Introduction}
\label{sec:introduction}

\begin{figure}[!t]
  \centering
  \includegraphics[width=\linewidth]{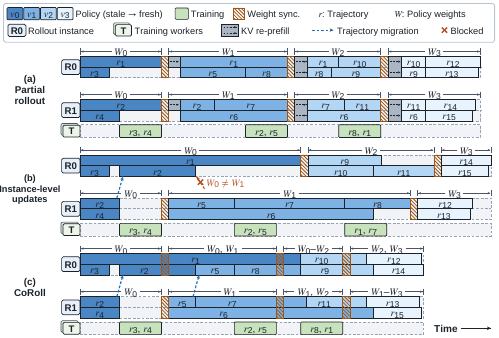}
  \caption{Asynchronous RL across three policy updates with two rollout
    instances and one trainer. Labels above each
    instance show resident policy weights. (a)~Partial rollout switches all
    instances to each new policy, pausing $r_1$ to rebuild its KV cache under
    $W_1$. (b)~Instance-level updates keep $r_1$ on \textsf{R0} under $W_0$, so
    $r_5$ ($W_1$) cannot migrate into \textsf{R0}'s empty slot. (c)~\systemname{}
    adds $W_1$ alongside $W_0$ on \textsf{R0} and decodes $r_1$ and $r_5$ in one
    batch under their bound policies.}
  \label{fig:coroll-motivation}
\end{figure}

Reinforcement learning (RL) post-training has become a key paradigm for
improving large language models (LLMs) on mathematical reasoning, code
generation, and multi-turn tool use~\cite{deepseek-r1,kimi-k1.5,dapo,retool}.
Each RL iteration alternates between two stages: rollout instances generate
trajectories autoregressively, and training workers consume completed
trajectories to update policy weights and synchronize them back to the rollout
instances. In reasoning and agentic tasks, rollout
dominates iteration time because trajectory lengths and tool-execution
latencies follow a long-tailed distribution~\cite{rollpacker,seer,laminar}. As
shorter trajectories finish, stragglers continue decoding in shrinking batches.
Each decode step still reads full model weights for only a few tokens, leaving
GPU compute underutilized~\cite{orca,vllm}.

Synchronous RL waits for a full batch of trajectories from the current policy
before updating weights, so these long-tail bubbles directly stall
training~\cite{hybridflow,rlhfuse,weave,seer}. Asynchronous RL relaxes this
barrier by allowing training workers to consume bounded-staleness trajectories
generated under recent policies~\cite{impala,areal,rollart,laminar}. Rollout
and training then run concurrently on separate GPU pools
(Figure~\ref{fig:coroll-motivation}). Consequently, new policy weights arrive
while rollout instances are still decoding unfinished trajectories from earlier
versions.

\begin{figure}[!t]
  \centering
  \includegraphics[width=\columnwidth]{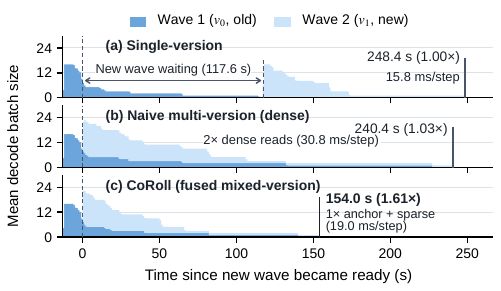}
  \caption{Stacked decode batch size on one GPU across two 16-trajectory
    DAPO-Math-17k~\cite{dapo} waves bound to $v_0$ and $v_1$. Wave~2 ($v_1$)
    becomes ready at $t=0$ once half of Wave~1 ($v_0$) finishes.}
  \label{fig:version-overlap}
\end{figure}

Existing asynchronous RL systems handle in-flight stragglers in two ways.
First, \emph{partial rollout} interrupts unfinished trajectories at each
update, switches all rollout instances to the new weights, and resumes
generation under the new policy (Figure~\ref{fig:coroll-motivation}(a)). This
approach, introduced in Kimi~k1.5~\cite{kimi-k1.5} and adopted by
AReaL~\cite{areal}, RollArt~\cite{rollart}, and verl~\cite{hybridflow},
keeps all instances on one policy version. However, it mixes tokens from
multiple policies within a single trajectory, which distorts off-policy
importance weights and can degrade RL
convergence~\cite{retrace,impala,async-rlhf,distrl,areal,laminar}. Moreover, each interrupted trajectory must
re-prefill its prompt and generated prefix to rebuild its key--value (KV)
cache, and this recomputation cost grows as contexts get
longer~\cite{laminar,rollart,sarathi-serve}.

Second, \emph{instance-level update} systems such as DORA~\cite{dora},
PSRL~\cite{staleflow}, and Laminar~\cite{laminar} update rollout instances
independently and consolidate stragglers onto instances holding their original
policy (Figure~\ref{fig:coroll-motivation}(b)). Keeping each trajectory on one
policy preserves \emph{trajectory-level policy consistency} and maintains RL
convergence~\cite{dora,laminar}. However, because underlying serving engines
such as vLLM~\cite{vllm} and SGLang~\cite{sglang} bind each instance to one
weight version at a time, requests cannot join a decode batch or migrate onto
an instance running a different policy, forcing old-version instances to finish
draining their stragglers before accepting new requests.

Because trajectory-level policy consistency does not require binding each
rollout instance to one weight version, we propose serving multiple policy
versions within each rollout instance so new requests and stragglers decode
together in one batch, each under its bound policy
(Figure~\ref{fig:coroll-motivation}(c)). Supporting
multiple versions per instance directly, however, hits both memory capacity and
memory bandwidth bottlenecks. Keeping a full weight copy per version shrinks the
KV cache, and launching separate decode kernels per version reads nearly
identical weights repeatedly from global memory. For example, two dense versions
achieve only a $1.03\times$ speedup over single-version rollout
(Figure~\ref{fig:version-overlap}).

\begin{figure}[!t]
  \centering
  \includegraphics[width=\columnwidth]{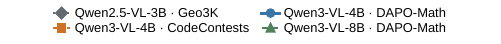}\par\vspace{1pt}
  \subcaptionbox{Adjacent version pairs\label{fig:sparsity-adjacent}}[0.516\columnwidth]{%
    \includegraphics[width=\linewidth]{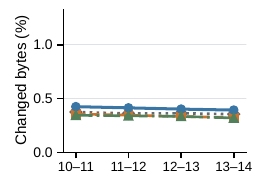}}\hfill
  \subcaptionbox{Distance from $v_{10}$\label{fig:sparsity-distance}}[0.462\columnwidth]{%
    \includegraphics[width=\linewidth]{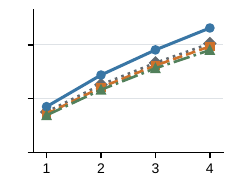}}
  \caption{BF16 language-backbone weight bytes modified between consecutive
    versions~(a) and with distance from $v_{10}$~(b).}
  \label{fig:coroll-weight-update-sparsity}
\end{figure}

What makes mixed-version rollout practical is that \emph{policy versions in
asynchronous RL are not independent models, but rather successive, nearly
identical snapshots of one evolving
policy}~\cite{skill-localization,ties-merging,dare,rl-subnetworks}. Recent
systems exploit this similarity to compress weight transfers between training
and rollout~\cite{pulse,areal-dte}, and across our RL workloads, fewer than
1\% of BF16 weight bytes change between consecutive policy versions
(Figure~\ref{fig:coroll-weight-update-sparsity}). \systemname{} brings this
sparsity inside each rollout instance to share not only weight storage across
active versions, but also the weight reads that dominate memory-bound decoding.
On the two-version trace in Figure~\ref{fig:version-overlap}, \systemname{}
reaches a $1.61\times$ speedup with exact BF16 reconstruction.

Building on this insight, \systemname{} addresses the memory capacity, memory
bandwidth, and load-balancing challenges of mixed-version rollout through three
designs:
{\setlength{\leftmargini}{1.35em}%
\begin{itemize}\setlength{\itemsep}{2pt}\setlength{\topsep}{3pt}\setlength{\parsep}{0pt}
  \item \textbf{Sparse policy version store (\S\ref{sec:version-store}).}
  To keep multiple policies in memory without shrinking the KV cache, each
  rollout instance stores its oldest active policy as a dense anchor and chains
  BF16 sparse updates across consecutive versions. Local oldest-first scheduling
  drains older versions first to advance the anchor sooner.

  \item \textbf{Stage-aware mixed-version inference (\S\ref{sec:mixed-inference}).}
  \systemname{} patches weights in place for compute-bound prefill GEMMs and
  fuses shared-memory weight reconstruction into a pipelined decode kernel to
  share weight reads across versions. Fixed-address metadata buffers keep
  pre-captured CUDA Graphs valid across version mixes.

  \item \textbf{Inter-instance load balancing (\S\ref{sec:load-balancing}).}
  To keep most instances on the single-version fast path, the rollout manager
  consolidates old trajectories onto straggler instances under normal load and
  spills or live-migrates KV caches across compatible instances under pressure.
\end{itemize}}

We implement \systemname{} on verl~\cite{hybridflow} and
vLLM~\cite{vllm} and evaluate it across 2B--8B models, NVIDIA Ampere
and Hopper GPUs, and 8--64 GPUs on math reasoning and multi-turn coding. With
four active policy versions, \systemname{} cuts
weight memory by 73.3\% over dense copies with zero synchronization stall,
reduces decode weight DRAM reads by $3.75\times$, and accelerates full decoder
blocks by $1.96$--$2.56\times$. \systemname{} achieves up to $2.90\times$ and
$2.53\times$ higher RL throughput than Laminar~\cite{laminar} and
PSRL~\cite{staleflow} without mid-trajectory policy switches, reaching partial
rollout's peak reward in 24\% less wall-clock time.

\section{Background}
\label{sec:background}
\subsection{Agentic Rollout}
\label{sec:bg-rollout}
A \emph{trajectory} records one RL episode from an initial prompt through the
model's generated responses. We refer to model-generated tokens as \emph{policy
tokens}. In multi-turn agentic tasks, a response can invoke external \emph{tool
execution}, such as a code sandbox or Python
interpreter~\cite{alphacode,retool}. The trajectory pauses generation during
tool execution and appends the returned feedback for another turn of prefill and
decoding~\cite{orca,vllm}.

Prefill processes prompt or tool-feedback tokens in parallel and amortizes
weight reads across many tokens~\cite{sarathi-serve}. Decoding generates one
policy token per active trajectory at each step, so GPU DRAM bandwidth becomes
the bottleneck once short trajectories finish and batches shrink. On one RTX
A6000 with Qwen3-VL-4B-Instruct~\cite{qwen3-vl} at a 4K context, shrinking the
decode batch from 32 to 1 raises mean per-token latency from 1.44 to 15.29~ms.

\subsection{Actor Update and Bounded Staleness}
\label{sec:bg-actor}
Disaggregated asynchronous RL overlaps rollout and training on separate GPU
pools by allowing off-policy actor updates on recent trajectories~\cite{areal,laminar}.
For a single-policy trajectory bound to version $v_g$ at generation and consumed
when the actor is at version $v_t$, its \emph{staleness} is $v_t - v_g$. Most
systems enforce a staleness bound $0 \le v_t - v_g \le
S$~\cite{areal,rollart,staleflow} and compensate for policy lag via off-policy
importance sampling~\cite{retrace,impala,async-rlhf,distrl,areal}. A larger $S$
lets stragglers span more policy updates, but increases policy lag. If a system neither drops nor interrupts in-flight
trajectories, training workers cannot advance from $v_t$ to $v_{t+1}$ until all
trajectories on $v_t - S$ finish. Otherwise, they would exceed the staleness
bound $S$.

\section{Motivation}
\label{sec:motivation}
\subsection{Limitations of Single-Version Rollout Engines}
\label{sec:motivation-gap}

Binding each rollout instance to one policy version~\cite{vllm,sglang} creates
two bottlenecks. First, an instance decoding old stragglers cannot admit
newer-version requests into empty batch slots. Second, live KV migration works
only between same-version instances, so $N$ instances can serve at most $N$
versions. In Figure~\ref{fig:version-overlap}, Wave~2 on $v_1$ becomes ready
once eight of the 16 Wave~1 trajectories on $v_0$ finish. A single-version
instance must drain Wave~1's longest straggler before switching to $v_1$. This
delays Wave~2 admission by 117.6~s and finishes in 248.4~s, whereas co-serving
both versions admits Wave~2 immediately and lifts the peak decode batch size
from 16 to 24.

Admitting multiple versions onto one instance, however, hits GPU memory capacity and
DRAM bandwidth walls when versions keep separate dense weights. Across the 7,361
mixed-version decode steps in Figure~\ref{fig:version-overlap}, reading two
dense models from global memory averages 30.8~ms per step and finishes in
240.4~s for a $1.03\times$ speedup. Sharing weight reads in \systemname{} cuts
mean mixed-step latency to 19.0~ms and finishes in 154.0~s for a $1.61\times$
speedup.

\begin{figure}[!t]
  \centering
  \includegraphics[width=\columnwidth]{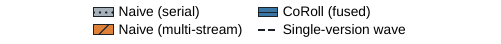}\par\vspace{1pt}
  \subcaptionbox{Decode speedup\label{fig:hbm-bandwidth-speedup}}[0.486\columnwidth]{%
    \includegraphics[width=\linewidth]{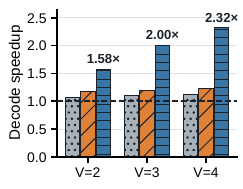}}\hfill
  \subcaptionbox{DRAM reads\label{fig:hbm-bandwidth-reads}}[0.486\columnwidth]{%
    \includegraphics[width=\linewidth]{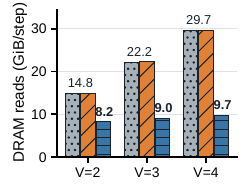}}
  \caption{Decode speedup over sequential single-version waves~(a) and 36-layer
    DRAM reads per step scaled from single-layer profiling~(b) for 2--4 active
    Qwen3-VL-4B versions on one RTX A6000 with four trajectories and a 1K
    context per version.}
  \label{fig:hbm-bandwidth-wall}
\end{figure}

Figure~\ref{fig:hbm-bandwidth-wall} shows how this DRAM bottleneck grows from
two to four active versions when all dense copies fit in GPU memory. From two
to four versions, DRAM reads per step double from 14.8 to 29.7~GiB under both
serial and multi-stream execution, which limits four-version speedup to
$1.13\times$ and $1.23\times$. Reusing anchor tiles in shared memory keeps
\systemname{}'s DRAM reads at 8.2--9.7~GiB per step and achieves a $2.32\times$
speedup at four versions.

\subsection{Opportunity and Design Challenges}
\label{sec:motivation-opportunity}

RL post-training updates modify only a small subset of parameters per
step~\cite{skill-localization,ties-merging,dare,rl-subnetworks}. Across
Qwen2.5-VL~\cite{qwen2.5-vl} and Qwen3-VL~\cite{qwen3-vl} runs, consecutive
policy versions differ in only $0.32$--$0.43\%$ of their BF16 language-backbone
weight bytes (Figure~\ref{fig:coroll-weight-update-sparsity}(a)), whereas cumulative
differences from a fixed version grow to $0.95$--$1.15\%$ over four updates
(Figure~\ref{fig:coroll-weight-update-sparsity}(b)). Because small
updates usually change only the lower byte of a two-byte BF16 weight,
$0.65$--$0.85\%$ of BF16 elements change per step across the same checkpoints.
This sparsity lets a rollout instance retain multiple versions in minimal GPU
memory and share weight reads during decoding. Turning this opportunity into an
efficient system raises three challenges.

\paragraph{Sliding-window version storage.}
\emph{How can a rollout instance retain and retire a moving window of policy
versions without stalling decoding or shrinking the KV cache?}
Asynchronous RL continuously publishes new policies and retires old ones.
Storing sparse updates relative to a fixed base accumulates modified positions
as version distance grows (Figure~\ref{fig:coroll-weight-update-sparsity}(b))
and requires costly update rewriting when moving the base. Chaining updates
between adjacent versions keeps each update small, but later updates cannot be
freed until the oldest anchor version finishes. Under FIFO scheduling, old
multi-turn trajectories returning from tool execution wait behind newer requests
and delay anchor retirement (\S\ref{sec:version-store}).

\paragraph{Stage-aware mixed-version execution.}
\emph{How can a rollout instance execute mixed-version batches efficiently
across prefill and decoding without stalling Tensor Cores or breaking CUDA
Graphs?}
Reconstructing dense weights in global memory amortizes over many tokens in
compute-bound prefill, but rereads full weights per version in memory-bound
decoding (Figure~\ref{fig:hbm-bandwidth-wall}). Fusing reconstruction into the
decode GEMM avoids redundant DRAM reads, yet sequential patching across versions
must not stall Tensor Cores or add costly block-wide barriers. In addition, the
set of active versions changes across steps while CUDA Graphs require fixed
buffer addresses (\S\ref{sec:mixed-inference}).

\paragraph{Version-aware cluster load balancing.}
\emph{How can cluster scheduling relieve KV-cache bottlenecks across versions
while keeping most steps on the single-version fast path?}
Allowing multiple versions per instance removes single-version migration
barriers, but mixing versions on every instance keeps old anchors alive
cluster-wide and gives up native single-version speed. Conversely, confining old
trajectories to a fixed set of straggler instances lets other instances run at
single-version speed, but stalls decoding once long contexts exhaust KV memory
on those straggler instances while latest-version instances still have free
space. The cluster scheduler must therefore consolidate same-version
trajectories under normal load, and mix or migrate trajectories across instances
when KV memory becomes tight (\S\ref{sec:load-balancing}).

\section{Overview}
\label{sec:overview}
\begin{figure}[!t]
  \centering
  \includegraphics[width=\linewidth]{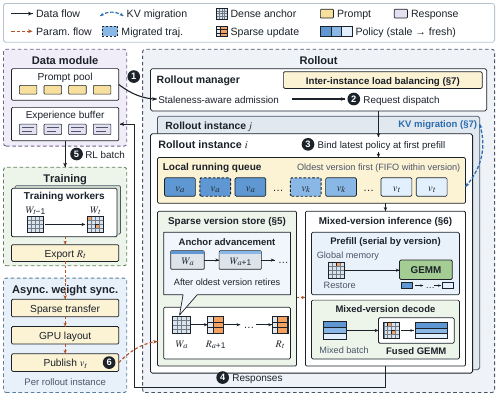}
  \caption{\systemname{} architecture: trajectory lifecycle
    (steps~\textbf{1}--\textbf{5}) and asynchronous sparse weight publication
    (step~\textbf{6}).}
  \label{fig:coroll-system}
\end{figure}

\systemname{} removes the single-version restriction on rollout instances while
keeping each trajectory on its original policy (Figure~\ref{fig:coroll-system}).
Inside each rollout instance, a \emph{sparse version store} with oldest-first
scheduling keeps active policy versions in minimal memory and retires old
anchors quickly (\S\ref{sec:version-store}). A \emph{stage-aware mixed-version
inference} engine shares weight reads across versions to increase decode batch
sizes (\S\ref{sec:mixed-inference}). Because mixed-version execution still adds
reconstruction and padding overhead compared with single-version kernels, an
\emph{inter-instance load balancer} in the rollout manager groups same-version
trajectories onto the same instances under normal load, and mixes or migrates
trajectories across instances when KV memory is tight (\S\ref{sec:load-balancing}).

Steps~\textbf{1}--\textbf{5} trace a trajectory's lifecycle across the data
module, rollout pool, and training pool. Prompts enter the rollout manager
(step~\textbf{1}), which limits how many prompts enter the rollout pool so that
their trajectories can be consumed within the staleness bound $S$. Ready
requests are dispatched oldest-version-first based on version affinity and free
KV space (step~\textbf{2}). A queued prompt remains unbound until its first
prefill, when it binds to the instance's latest published policy $v_g$
(step~\textbf{3}). The trajectory keeps $v_g$ until completion, including across
tool calls and live KV migrations. Completed trajectories enter the experience
buffer and form bounded-staleness training batches (steps~\textbf{4}--\textbf{5}).

Step~\textbf{6} closes the update loop without pausing rollout. After each actor
update, training workers extract the BF16 weights that changed from $W_{t-1}$ to
$W_t$ and broadcast one sparse update $R_t$. Each rollout instance packs $R_t$
into GPU tile records in the background and atomically appends $v_t$ to its
update chain while active trajectories continue decoding
(\S\ref{sec:sparse-chain}).
\section{Sparse Policy Version Store}
\label{sec:version-store}
Each rollout instance retains a sliding window of active policy versions without
shrinking its KV cache or stalling decoding. \systemname{} combines a forward
sparse update chain (\S\ref{sec:sparse-chain}) with oldest-first scheduling
that retires old anchors quickly (\S\ref{sec:oldest-first}).

\subsection{Anchor-Chain Storage and Asynchronous Publication}
\label{sec:sparse-chain}
\begin{figure}[!t]
  \centering
  \includegraphics[width=\columnwidth]{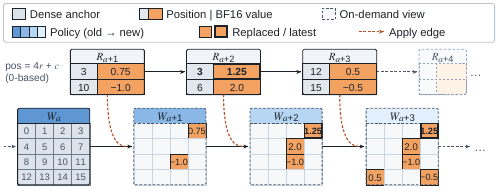}
  \caption{Chain reconstruction from dense anchor $W_a$ and sparse updates.
    Applying $R_{a+1}$ and $R_{a+2}$ in order updates position~3 to $0.75$ in
    $W_{a+1}$ and $1.25$ in $W_{a+2}$.}
  \label{fig:coroll-sparse-storage}
\end{figure}

Each rollout instance stores only its oldest active policy version $W_a$ as a
full BF16 matrix in GPU global memory, called the \emph{dense anchor}
(Figure~\ref{fig:coroll-sparse-storage}). Each newer version $W_k$ stores a
\emph{sparse update} $R_k$ containing the position and new BF16 value of every
weight that changed from $W_{k-1}$. Applying $R_{a+1}, \ldots, R_k$ to $W_a$ in
order reconstructs $W_k$ bit-exactly. Unlike keeping the newest policy dense,
publishing $W_t$ is append-only: the instance writes $R_t$ into new memory
without overwriting weights in use, and advancing $W_a$ to $W_{a+1}$ leaves
$R_{a+2}, \ldots, R_t$ valid without rewriting.

\paragraph{Asynchronous weight publication.}
\label{sec:publish-bind}
After each actor update under FSDP~\cite{fsdp}, every training worker compares
its updated BF16 shard against a pinned host copy of $W_{t-1}$ and extracts each
changed weight as a four-byte flat element index and a two-byte BF16 value.
Training workers broadcast all non-empty updates in one collective message. Let
$p$ be the fraction of BF16 elements changed per update. Since each changed weight
 sends six bytes versus two in BF16, each broadcast
transfers $3p$ of dense model bytes, or $2.4\%$ at $p = 0.8\%$.

\paragraph{Tile-aligned GPU storage.}
Storing six-byte flat-index records directly on the GPU would waste memory and
prevent thread blocks from reading updates in tile order during decoding,
requiring runtime coordinate division. Upon receiving $R_t$ in host memory, each
rollout instance instead groups linear-layer updates into $16\times64$ tiles
aligned with our decode kernel (\S\ref{sec:mixed-decode-gemm}) while leaving raw
flat indices on the host. On the GPU, each tile stores one four-byte start
offset, adding $0.2\%$ of dense weight bytes per version. Because a
$16\times64$ tile contains $1{,}024$ elements, each changed weight fits in a
four-byte record that pairs a two-byte in-tile offset with its two-byte BF16
value. Packing runs on a background CUDA stream before the instance atomically
appends $v_t$ to its active chain. Across $V \le S + 1$ resident versions, the
$V - 1$ sparse updates add about $2p(V - 1)$ of one dense model's bytes on the
GPU, or $1.6\%$ per extra version at $p = 0.8\%$.

\subsection{Oldest-First Scheduling for Anchor Advancement}
\label{sec:oldest-first}

Because newer versions depend on earlier updates in the chain, an instance
retires versions strictly from the oldest end. A version stays active on an
instance while any running, waiting, or migrating trajectory uses it, and the
rollout manager keeps an old version resident on at least one instance per
machine while trajectories on that version execute external tools
(\S\ref{sec:lb-placement}). Once no trajectory needs $v_a$ and in-flight GPU
reads finish, the instance applies $R_{a+1}$ to $W_a$ in place and frees
$R_{a+1}$ in $O(1)$ time with respect to $V$.

Conventional serving engines schedule requests in first-in, first-out (FIFO)
order. In agentic RL, trajectories pause for tool execution or live KV migration
and re-enter the queue later, so FIFO places returning old-version turns behind
newly arrived prompts and keeps old anchors alive. To retire anchors sooner,
\systemname{} prioritizes older policy versions locally. Running trajectories
keep their allocated KV blocks and decode together ordered by bound version from
oldest to newest, breaking ties by arrival time and placing unbound prompts
last. Waiting prompts and returning tool turns enter free slots in the same
oldest-version-first order. If growing contexts exhaust free KV blocks, the
scheduler evicts newest-version requests first so old multi-turn trajectories
finish uninterrupted.

Finishing older trajectories first benefits both rollout and training. Locally,
draining $v_a$ lets the instance advance its anchor, free $R_{a+1}$, and shorten
reconstruction chains, returning the instance to native single-version execution
once only the latest version remains. Cluster-wide, finishing trajectories on
$v_t - S$ lets training workers start the next policy update without waiting at
the staleness bound (\S\ref{sec:eval-ablation}).

\section{Stage-Aware Mixed-Version Inference}
\label{sec:mixed-inference}
In a mixed-version batch, each token row must run under the policy version bound
to its trajectory. \systemname{} handles small operators uniformly
(\S\ref{sec:forward-pass}) and reconstructs linear weights at the memory level
where reuse is most effective: global memory for compute-bound prefill
(\S\ref{sec:version-grouped-prefill}) and shared memory for memory-bound decoding (\S\ref{sec:mixed-decode-gemm}).

\subsection{Operator-Level Version Selection}
\label{sec:forward-pass}
\systemname{} handles each Transformer operator according to its parameter size
and memory access pattern. For \textbf{embedding lookup}, one kernel reads each
token's row from the dense anchor table and applies sparse updates along the
chain up to its bound policy. For \textbf{one-dimensional norms and biases} such
as RMSNorm scales, parameters occupy negligible memory, so \systemname{} caches
one dense vector per resident version and selects each row's vector inside a
single kernel. \textbf{Parameter-free operators} such as attention, residual
addition, and SiLU run native kernels unmodified. Prefix-cache
keys~\cite{sglang} include the bound policy version so
PagedAttention~\cite{vllm} shares KV blocks only within the same version.
\textbf{Linear projections}, including QKV, output, MLP, and LM head layers,
dominate model memory and DRAM traffic and thus use stage-specific
reconstruction.

\subsection{Version-Grouped In-Place Prefill}
\label{sec:version-grouped-prefill}
\begin{figure}[!t]
  \centering
  \includegraphics[width=\columnwidth]{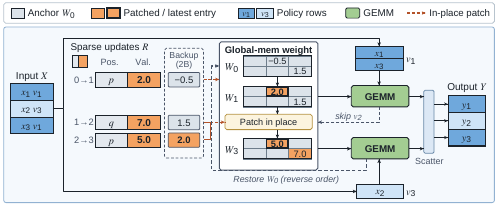}
  \caption{Version-grouped in-place prefill in GPU global memory. \systemname{}
    patches $W_0$ to $W_1$ for $x_1$ and $x_3$, applies $R_2$ and $R_3$ to form
    $W_3$ for $x_2$ while skipping empty $v_2$, and restores $2.0$ then $-0.5$
    at position~$p$ in reverse order to recover $W_0$.}
  \label{fig:coroll-prefill-inplace}
\end{figure}
\begin{figure*}[!t]
  \centering
  \includegraphics[width=\textwidth]{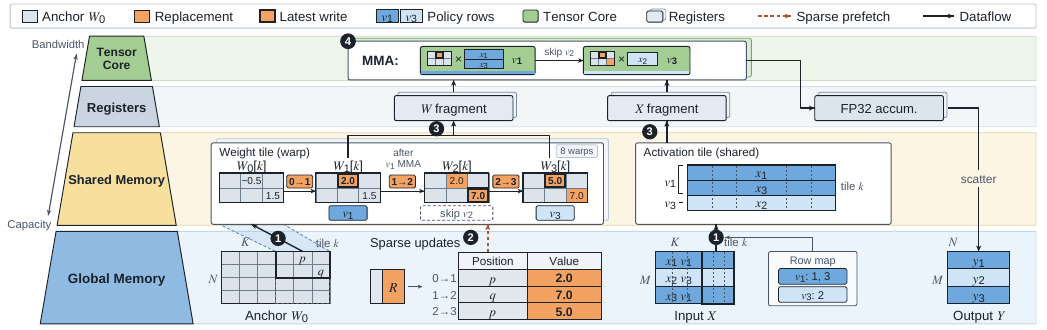}
  \caption{Fused mixed-version decode across one $K$-tile: cooperative tile load
    into shared memory~(step~\textbf{1}), warp-private $16\times64$ weight
    patching~(step~\textbf{2}), fragment load~(step~\textbf{3}), and
    per-version Tensor Core MMA~(step~\textbf{4}). Empty version $v_2$ skips
    steps~\textbf{3}--\textbf{4}.}
  \label{fig:coroll-fused-decode}
\end{figure*}

Whenever a step includes prefill or chunked-prefill requests, vLLM packs their
tokens and any co-scheduled decode tokens into one large activation matrix,
making linear layers compute-bound. \systemname{} therefore runs all token rows
in that step together via in-place prefill, while pure-decode steps use the
fused kernel in \S\ref{sec:mixed-decode-gemm}. When all
rows use anchor $v_a$ or a layer has no sparse updates, \systemname{} invokes
the native dense GEMM directly. Otherwise, it groups token rows by policy
version from oldest to newest and steps forward along the update chain from
$v_a$ in GPU global memory (Figure~\ref{fig:coroll-prefill-inplace}).

Before overwriting a changed weight entry in place, \systemname{} saves its
previous two-byte BF16 value in a temporary buffer while keeping the target
position from the update record. Whenever the reached version has active rows,
\systemname{} runs one dense GEMM and scatters outputs back to their original
batch indices, whereas empty intermediate versions apply their updates and skip
the GEMM. After the final group completes, saved BF16 values are restored in
reverse update order to recover $W_a$ bit-exactly. Because each instance runs
steps sequentially on one compute stream, stream order finishes this pass before
the next layer or step reads $W_a$.

\subsection{Fused Mixed-Version Decode Kernel}
\label{sec:mixed-decode-gemm}

In pure-decode steps, each trajectory contributes one token row, so separate
per-version GEMMs would reread nearly identical weights from global memory.
\systemname{} eliminates these redundant DRAM reads by fusing shared-memory
weight reconstruction with Tensor Core matrix multiplication
(Figure~\ref{fig:coroll-fused-decode}). For each $K$-tile, a thread block loads
the anchor tile once and reuses it across all active versions.

To see how much weight traffic fused reuse saves, consider one weight tile of
$D$ bytes. Let $A$ be the number of policy versions with active rows in this
tile, and let $L$ be the number of sparse updates from the anchor to the newest
of these versions. Here $L$ can exceed $A - 1$ when intermediate versions have
no active rows: in Figure~\ref{fig:coroll-fused-decode}, only $v_1$ and $v_3$
have active rows ($A = 2$), yet the kernel still applies all three updates from
$v_0$ to $v_3$ ($L = 3$). If each update changes a fraction $p$ of the tile,
running $A$ separate GEMMs reads $A D$ weight bytes. In our fused kernel, each
changed weight reads one four-byte GPU record (\S\ref{sec:sparse-chain}), twice
the size of a two-byte BF16 weight, so each sparse update reads $2pD$ bytes.
Reading one anchor tile and $L$ updates transfers about $D(1 + 2pL)$ bytes,
ignoring small tile-offset metadata:
\begin{equation}
  \frac{Q_{\mathrm{serial}}}{Q_{\mathrm{fused}}} \approx \frac{A}{1 + 2pL}.
  \label{eq:coroll-weight-traffic}
\end{equation}
When four consecutive versions are active ($A = 4, L = 3$) at $p = 0.8\%$, fused
reuse reduces weight reads by $3.82\times$, and approaches serial GEMM traffic
only as $2pL$ nears $A - 1$.

\paragraph{Warp-private weight slices and row grouping.}
Turning shared weight reads into kernel speedup requires updating weights in
shared memory without stalling Tensor Cores on cross-warp barriers. If all warps
in a thread block shared one weight tile, each version step would need two
block-wide barriers: one before patching so no warp overwrites weights another
warp is still reading, and one after patching before loading fragments. Instead,
\systemname{} splits the output tile across columns so each warp owns a separate
weight slice while sharing the read-only activation tile.

Each eight-warp thread block computes a $64\times128$ output tile over 64 input
rows and steps along $K$ in chunks of 64. All eight warps share one $64\times64$
activation tile in shared memory, while each warp owns a private $16\times64$
weight slice labeled \textsf{Weight tile (warp)} in
Figure~\ref{fig:coroll-fused-decode}. Because each 32-bit record
(\S\ref{sec:sparse-chain}) pre-encodes the offset within this slice alongside
the new BF16 value, warps patch their slices without coordinate math and
synchronize only within each warp.

Along the row dimension, Tensor Core \texttt{mma} instructions run on 16-row
groups. A row map gathers inputs from $X$ and scatters outputs to $Y$ from
oldest to newest version without reordering matrices in global memory, forming
up to four 16-row groups per block tile. Grouping $b_v$ rows of version $v$
together uses $16\lceil b_v / 16 \rceil$ tile rows, ensuring that each active
version has at most one partially filled 16-row group. However, mixing versions
can still add padding that a single-version batch avoids, so the rollout manager
prefers to run trajectories from the same version on the same instance whenever
KV-cache space allows (\S\ref{sec:load-balancing}).

\paragraph{Per-tile execution stages.}
Each $K$-tile iteration runs four stages (Figure~\ref{fig:coroll-fused-decode}).
\textbf{(1)~Tile loading.} Threads load anchor tile $W_a[k]$ and mapped rows of
$X$ into shared memory via \texttt{cp.async}. \textbf{(2)~Warp-local patching.}
Stepping forward from $v_a$, each warp patches its private weight slice in
shared memory, using only warp-level synchronization between versions.
\textbf{(3)~Fragment loading.} For versions with active rows in the block tile,
warps load patched weight and activation fragments into registers.
\textbf{(4)~Tensor Core computation.} Tensor Cores execute \texttt{mma}
instructions and accumulate in FP32 registers. Empty intermediate versions apply
updates in stage~(2) and skip stages~(3)--(4), such as $v_2$ between $v_1$ and
$v_3$ in Figure~\ref{fig:coroll-fused-decode}. After the $K$ loop, BF16 outputs
scatter to $Y$.

\begin{figure}[!t]
  \centering
  \includegraphics[width=\columnwidth]{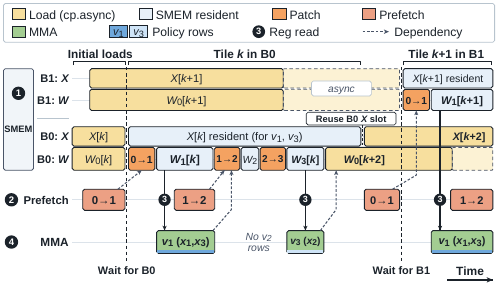}
  \caption{Two-level software pipeline overlapping tile $k+1$ loads with tile
    $k$ compute across \textsf{B0}/\textsf{B1} and prefetching next-version
    update records during current-version MMA.}
  \label{fig:coroll-fused-decode-pipeline}
\end{figure}

\paragraph{Two-level software pipeline.}
A two-level software pipeline hides global-memory and patching latency
(Figure~\ref{fig:coroll-fused-decode-pipeline}). Across
tiles, double buffering alternates \textsf{B0} and \textsf{B1} to overlap
loading tile $k+1$ with computing on tile $k$. Within tile $k$, each warp
prefetches update records for the next version into registers during
current-version \texttt{mma} execution. Because each warp owns its weight slice, 
it can reload the next anchor tile as
soon as its last weight fragments enter registers, whereas the shared activation
buffer waits until all eight warps finish reading it. On Hopper GPUs, the same
XOR-swizzled slice layout matches hardware \texttt{SWIZZLE\_128B} tiles, letting
two producer warps stage anchor tiles via TMA and sparse records via
\texttt{cp.async} across a four-stage ring.

\paragraph{Fast paths and small-batch parallelism.}
When an entire decode step uses only the anchor version, the worker skips custom
hooks and replays vLLM's native CUDA Graphs directly. Within a mixed-version
step, any 64-row block tile whose rows all use $v_a$ also bypasses sparse
patching. When small decode batches produce too few 64-row block tiles to fill
the GPU, the kernel splits $K$ across thread blocks and accumulates partial sums
with in-place device atomics.

\paragraph{Reusing CUDA Graphs across policy versions.}
CUDA Graphs freeze kernel input addresses at capture time, so changing active
versions across steps would normally trigger costly graph recaptures. Instead,
each worker pre-captures one custom CUDA Graph per batch-size bucket at startup.
When an active batch is smaller than its bucket, \systemname{} pads the batch
using versions already present rather than adding extra version groups. All
captured mixed-version kernels read runtime metadata from fixed-address GPU
buffers, including the row-to-version map, per-version 1D vectors, and
per-layer tile-offset and record pointers. Whenever the batch's version mix
changes, a new policy arrives, or the anchor advances, the worker updates these
buffers in place without recapturing the CUDA Graph.

\section{Inter-Instance Load Balancing}
\label{sec:load-balancing}
Mixed-version execution removes version isolation across rollout instances, but
still incurs weight-patching and row-padding overhead compared with native
single-version kernels. \systemname{} therefore uses version mixing to absorb
load imbalance rather than making it the default mode. Within each machine, the
rollout manager groups same-version trajectories during request dispatch in
\S\ref{sec:lb-placement} and uses cost-aware live KV migration to rebalance
dynamic load in \S\ref{sec:lb-algorithm}.

\subsection{Version-Consolidating Request Dispatch}
\label{sec:lb-placement}
When a new policy $v_t$ arrives on a machine while older trajectories are still
active, the manager partitions the machine's instances into
\emph{latest-version instances} and \emph{straggler instances}. It reserves at
least half of the instances for $v_t$, and each latest-version instance advances
its anchor to $v_t$ once its remaining old trajectories finish or migrate out.
Within the remaining instances, the manager selects only enough straggler
instances to hold the KV caches and batch slots of unfinished old trajectories,
choosing instances that already run old trajectories first. When multiple old
versions remain active, straggler instances are assigned across old versions
from oldest to newest according to each version's allocated KV blocks and
active trajectories, so instances serving newer old versions can advance their
anchors without waiting
for the oldest version. Once all old trajectories finish, straggler instances
rejoin the latest-version pool.

Because trajectory lengths vary widely, two instances serving the same number of
requests can differ sharply in free KV memory. Following
Llumnix~\cite{llumnix}, the manager measures free KV blocks per active request
on instance $i$ as $F_i = U_i / \max(N_i, 1)$, where $U_i$ is free KV blocks
and $N_i$ counts running, waiting, and tool-executing trajectories. Each
instance keeps a small KV headroom reserve and enters \emph{KV pressure} once
its free blocks fall below this reserve. Ready prompts and returning tool turns
are dispatched from oldest to newest policy version, with unbound prompts
targeting $v_t$. To preserve version affinity, each request goes to the instance
with the largest $F_i$ among those assigned to its policy version and not under
KV pressure. If all matching instances are full or under KV pressure, the
request spills over to the version-compatible instance with the largest $F_i$
without waiting.

\subsection{Cost-Aware Live KV Migration}
\label{sec:lb-algorithm}
\input{algorithms/coroll-load-balance}

As trajectories finish or grow during decoding, initial dispatch can leave mixed
versions on an instance or create KV imbalance across instances. As summarized
in Algorithm~\ref{alg:coroll-load-balance}, the manager runs at most one
migration per machine at a time. When no instance is under KV pressure, it first searches for a
\emph{version-consolidation move} in lines~2--4: moving an isolated old
trajectory onto a matching straggler instance, or moving a newer spillover
request back onto a latest-version instance so both run single-version batches.

When an instance enters KV pressure, the manager evaluates migrations from
source $s$ to version-compatible destination $d$ to reduce machine-wide freeness
variance $\Phi = \sum_i (F_i - \bar{F})^2$ in lines~6--13, where $\bar{F}$ is
the mean of $F_i$. Moving trajectory $r$ frees $u_s$ KV blocks on $s$ and
requires $u_d$ blocks on $d$, where $u_d$ can exceed $u_s$ because GRPO
responses to the same prompt share prefix blocks on $s$. A candidate move must
fit within $d$'s slot limit $L_d$ and free blocks $U_d$, reduce $\Phi$ by more
than $\epsilon$, and keep $F'_s \le F'_d$ after the move so requests do not
oscillate between instances. Unprefilled waiting requests have $B_r = 0$ and
take highest priority because they copy no KV blocks. Remaining candidates are
ranked by variance reduction per estimated transfer second,
$q = (\Phi - \Phi') / (\alpha + B_r / \widehat{\beta})$, where $\alpha$ is fixed
handoff latency, $B_r$ is $r$'s KV size in bytes, and $\widehat{\beta}$ is
measured host-memory bandwidth.

To execute a selected move, the manager reserves one request slot and $u_d$ KV
blocks on $d$. Through pinned host memory, a background thread pre-copies $r$'s
completed KV blocks while $r$ continues decoding on $s$. At a step boundary, $s$
pauses only $r$ to transfer its final KV blocks, sampling state, and bound
policy version, and frees its KV blocks asynchronously once $d$ resumes
decoding.

\section{Implementation}
\label{sec:implementation}
We implement \systemname{} on verl v0.5.0~\cite{hybridflow} and
vLLM 0.22.0~\cite{vllm} in roughly 10K lines of Python, 820 lines of
CUDA C++, and 200 lines of Triton~\cite{triton}. The Python runtime implements
the sparse version store, asynchronous FSDP update extraction, rollout
scheduling, and live KV migration. CUDA C++ implements in-place anchor updates
and Ampere\slash Hopper decode GEMMs, while Triton implements versioned
embedding lookup and RMSNorm. We used AI coding agents to assist with
implementation and debugging, and all code was reviewed and verified by the
authors.

\setcounter{dbltopnumber}{1}
\renewcommand{\dblfloatpagefraction}{0.95}
\section{Evaluation}
\label{sec:evaluation}

We evaluate \systemname{} to answer four questions:
(1)~How much does mixed-version rollout improve end-to-end RL throughput, and
under what workload and cluster conditions (\S\ref{sec:eval-e2e})?
(2)~Does \systemname{} preserve training quality while accelerating wall-clock
convergence (\S\ref{sec:eval-convergence})?
(3)~How much does each design choice contribute beyond sparse weight transfer
(\S\ref{sec:eval-ablation})?
(4)~Can multiple policy versions be stored, synchronized, and executed with low
overhead (\S\ref{sec:eval-operators}--\S\ref{sec:eval-memory})?

\subsection{Experimental Setup}
\label{sec:eval-setup}

\paragraph{Testbed.}
We run distributed experiments on up to eight nodes and 64 GPUs. Each node has
eight 48\,GiB NVIDIA RTX A6000 GPUs, two 32-core Xeon Platinum 8358 CPUs,
512\,GiB RAM, and 200\,Gb/s HDR InfiniBand. Four-node 32-GPU runs use two nodes
for 16 $\text{TP}=1$ rollout instances and two nodes for eight-way
FSDP2~\cite{fsdp} trainers, and 8-, 16-, and 64-GPU runs keep this 1:1 split.
Single-GPU benchmarks run on one RTX A6000, and cross-architecture kernel tests
additionally use an 80\,GiB NVIDIA H800 GPU. All systems use Python~3.12,
PyTorch~2.11.0~\cite{pytorch2} with CUDA~12.8, vLLM~0.22.0~\cite{vllm}, and
Ray~2.49.1~\cite{ray}.

\begin{figure*}[!t]
  \centering
  \includegraphics[width=\textwidth]{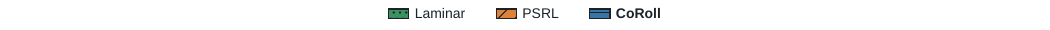}\par\vspace{1pt}
  \subcaptionbox{8B CodeContests\label{fig:eval-e2e-flagship-cc}}[0.257\textwidth]{%
    \includegraphics[width=\linewidth]{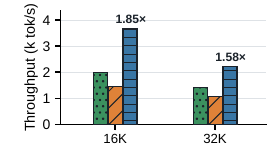}}\hfill
  \subcaptionbox{8B DAPO-Math-17k\label{fig:eval-e2e-flagship-math}}[0.240\textwidth]{%
    \includegraphics[width=\linewidth]{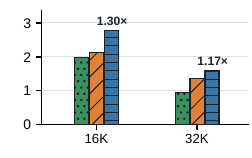}}\hfill
  \subcaptionbox{Batch size $B$, 8B\label{fig:eval-e2e-batch}}[0.240\textwidth]{%
    \includegraphics[width=\linewidth]{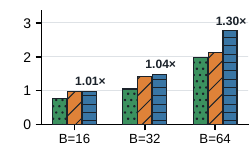}}\hfill
  \subcaptionbox{Response budget, 4B\label{fig:eval-e2e-sens-budget}}[0.240\textwidth]{%
    \includegraphics[width=\linewidth]{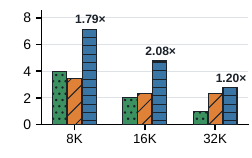}}\par\vspace{2.5pt}
  \subcaptionbox{Staleness bound $S$, 4B\label{fig:eval-e2e-sens-staleness}}[0.257\textwidth]{%
    \includegraphics[width=\linewidth]{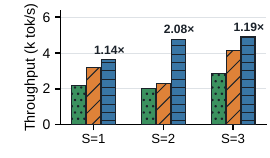}}\hfill
  \subcaptionbox{Model size\label{fig:eval-e2e-sens-model}}[0.240\textwidth]{%
    \includegraphics[width=\linewidth]{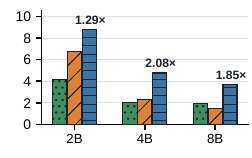}}\hfill
  \subcaptionbox{Weak scaling, 4B\label{fig:eval-e2e-sens-scale}}[0.240\textwidth]{%
    \includegraphics[width=\linewidth]{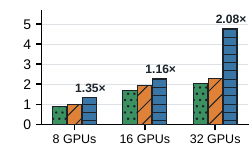}}\hfill
  \subcaptionbox{Strong scaling, 8B\label{fig:eval-e2e-strong}}[0.240\textwidth]{%
    \includegraphics[width=\linewidth]{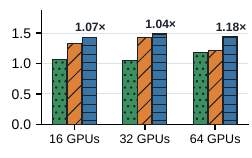}}
  \caption{End-to-end RL throughput on 8B workloads~(a,b), workload
    pressure~(c--e), and model and cluster scaling~(f--h). Numbers above
    \systemname{} bars denote speedup over the stronger baseline, while
    per-baseline peaks reach $2.90\times$ over Laminar in~(d, 32K) and
    $2.53\times$ over PSRL in~(a, 16K).}
  \label{fig:eval-e2e-flagship}
  \label{fig:eval-e2e-sensitivity}
\end{figure*}

\paragraph{Models and workloads.}
We evaluate BF16 Qwen3-VL-Instruct~\cite{qwen3-vl} at 2B, 4B, and 8B parameters
on \textbf{CodeContests}~\cite{alphacode} Python~3 coding with sandbox test
feedback and \textbf{DAPO-Math-17k}~\cite{dapo} math reasoning with a Python
interpreter via ReTool~\cite{retool}. Each trajectory allows up to 9 model turns
and 8 tool calls with 256-token feedback caps, a 2K prompt limit, and an 8K,
16K, or 32K response budget.

\paragraph{Baselines.}
All systems share the same vLLM~0.22.0 engine and FSDP2 trainer. We compare
against two \emph{policy-consistent} baselines that keep every trajectory on its
bound policy. \textbf{PSRL}~v0.0.1~\cite{staleflow} is the open-source StaleFlow
release with partial rollout disabled, where instances pull dense weights from a
parameter server and migrate requests within same-version groups.
\textbf{Laminar}~v0.1.0~\cite{laminar} relays dense weights via host memory and
consolidates stragglers onto old-version instances with Repack. In
Section~\ref{sec:eval-convergence}, we also evaluate
\textbf{verl-partial}~v0.9.1~\cite{hybridflow}, a \emph{policy-mixing} reference
that interrupts active trajectories at each update, switches all instances to
the new policy, and re-prefills their prefixes.

\paragraph{Settings and metrics.}
All systems run GRPO~\cite{deepseek-r1} with $n=4$ responses per prompt on the
same prompt queue and enforce staleness bound $S$ without dropping samples.
Unless noted otherwise, distributed runs use Qwen3-VL-4B on CodeContests across
32 GPUs with a 16K budget, $B=64$ prompts per update, and $S=2$. We report
\emph{policy tokens/s}, defined as consumed policy tokens divided by wall-clock
time, alongside mid-trajectory policy switches.

\subsection{End-to-End RL Throughput}
\label{sec:eval-e2e}

\begin{figure}[!b]
  \centering
  \includegraphics[width=\columnwidth]{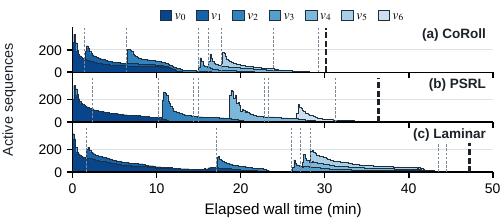}
  \caption{Stacked active rollout sequences by policy version on 16-GPU
    CodeContests. Dashed lines mark actor updates.}
  \label{fig:eval-rollout-concurrency}
\end{figure}

\paragraph{Overall performance.}
\systemname{} improves end-to-end RL throughput across all 16 configurations in
Figure~\ref{fig:eval-e2e-flagship} while keeping every trajectory on its bound
policy, achieving $1.22$--$2.90\times$ speedup over Laminar and
$1.01$--$2.53\times$ over PSRL. Gains are most pronounced on CodeContests,
where multi-turn debugging stretches mean responses to 4.5K--6.8K tokens and
yields $1.58$--$2.90\times$ speedup over Laminar and $1.20$--$2.53\times$ over
PSRL in Figure~\ref{fig:eval-e2e-flagship}(a) and~(d)--(g). On shorter-tailed 
DAPO-Math-17k with 1.8K--2.1K mean tokens, \systemname{}
achieves $1.22$--$1.67\times$ speedup over Laminar and $1.01$--$1.30\times$ over
PSRL in Figure~\ref{fig:eval-e2e-flagship}(b),~(c), and~(h).

\paragraph{Understanding throughput gains.}
\systemname{} accelerates rollout by letting newly admitted trajectories fill
decode slots that single-version systems leave idle. Across the eight rollout
instances in Figure~\ref{fig:eval-rollout-concurrency}, active concurrency drops
sharply after each actor update in PSRL and Laminar because instances holding
older policies must finish draining stragglers before loading new weights.
\systemname{} instead admits newer-version requests onto straggler instances
immediately, drains older versions first, and rebalances KV load with a median
trajectory pause of 0.21\,s. Mean decode batch size rises from 4.8 to 8.3--12.5
while 51.1--64.1\% of steps stay on the single-version fast path, cutting total
runtime to 30.1\,min versus 36.4\,min for PSRL and 47.2\,min for Laminar.

\begin{figure*}[t]
  \centering
  \subcaptionbox{Step-to-reward\label{fig:eval-step-to-reward}}[0.316\textwidth]{%
    \includegraphics[width=\linewidth]{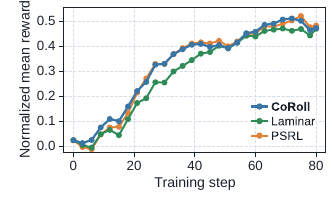}}\hfill
  \subcaptionbox{Time-to-reward\label{fig:eval-time-to-reward-wall}}[0.296\textwidth]{%
    \includegraphics[width=\linewidth]{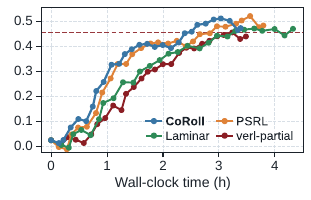}}\hfill
  \subcaptionbox{Update sparsity \& payload\label{fig:eval-conv-sparsity}}[0.368\textwidth]{%
    \includegraphics[width=\linewidth]{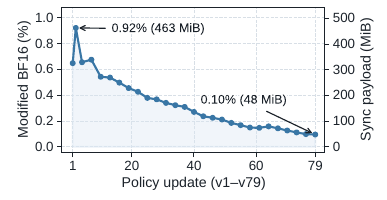}}
  \caption{80-update convergence and sparsity on 8B DAPO-Math-17k at $B=16$.
    The dashed line in~(b) marks verl-partial's peak.}
  \label{fig:eval-time-to-reward}
\end{figure*}

\paragraph{Impact of workload pressure.}
Mixed-version rollout brings the largest gains when stragglers compete with new
requests for rollout capacity, and adds negligible overhead when contention is
low. At $B=16$ on 8B DAPO-Math-17k in Figure~\ref{fig:eval-e2e-batch}, 16
rollout instances have enough spare capacity to isolate new versions naturally.
\systemname{} runs 98.9\% of decode steps on its single-version fast path,
matching PSRL at $1.01\times$ and beating Laminar by $1.28\times$. Raising $B$
to 64 occupies all instances with in-flight stragglers and widens
\systemname{}'s speedup to $1.30\times$ over PSRL and $1.40\times$ over
Laminar. Extending the response budget from 8K to 16K in
Figure~\ref{fig:eval-e2e-sens-budget} intensifies tail contention and lifts
speedup over the stronger baseline from $1.79\times$ to $2.08\times$. At 32K,
large per-trajectory KV caches cap concurrency across all systems, narrowing
\systemname{}'s lead over PSRL to $1.20\times$ while widening it to $2.90\times$
over Laminar's KV-starved straggler instances. Relaxing $S$ from $1$ to $3$ in
Figure~\ref{fig:eval-e2e-sens-staleness} doubles \systemname{}'s mean decode
batch from 6.5 to 13.2. Speedup peaks at $2.08\times$ at $S=2$, where three
active versions fragment single-version instances, and remains $1.19\times$ at
$S=3$ as more short trajectories from newer versions hide straggler latency in
the baselines. Without a staleness bound on 16-GPU 8B, Laminar reaches 2.79K
tokens/s only by letting staleness reach P95~6 and max~7.

\paragraph{Impact of model size.}
Larger models amplify \systemname{}'s advantage by increasing small-batch
weight-read costs and tightening KV cache capacity. As Qwen3-VL scales from 2B
to 4B and 8B in Figure~\ref{fig:eval-e2e-sens-model}, straggler instances hit
KV capacity limits sooner and rely more heavily on mixed-version batching and
live KV migration, raising mixed-version decode steps from 25.3\% on 2B to
38.0\% on 8B. Thus, \systemname{}'s speedup over PSRL grows from
$1.29\times$ on 2B to $2.08\times$ on 4B and $2.53\times$ on 8B, while Laminar's
host relays avoid 16.3\,GiB pull stalls on 8B to become the stronger baseline at
$1.85\times$.

\paragraph{Cluster scalability.}
Weak and strong scaling affect version contention in opposite ways. Under weak
scaling from 8 to 32 GPUs with $B$ scaled proportionally in
Figure~\ref{fig:eval-e2e-sens-scale}, \systemname{} scales nearly linearly from
1.33K to 2.26K and 4.76K tokens/s. At 8 GPUs, splitting four rollout instances
across three active versions starves new policies in single-version baselines,
giving \systemname{} a $1.35\times$ lead. Doubling to eight single-node rollout
instances at 16 GPUs eases version partitioning and narrows the lead to
$1.16\times$. At 32 GPUs across two rollout nodes, heavier 256-trajectory tails
and cross-node 9.0\,GiB weight transfers stall PSRL and Laminar near
2.04K--2.29K tokens/s, widening \systemname{}'s speedup to $2.08\times$ because
straggler instances share slots with new versions and stream sparse updates in
the background. Under strong scaling at fixed $B=32$ on 8B
DAPO-Math-17k in Figure~\ref{fig:eval-e2e-strong}, expanding from 16 to 32 GPUs
halves per-instance load and narrows \systemname{}'s lead over PSRL from
$1.07\times$ to $1.04\times$, consistent with small $B$. Scaling further to 64 GPUs 
across eight nodes bottlenecks PSRL on cross-node
16.3\,GiB weight pulls, while \systemname{} streams 0.36\,GiB sparse updates in
the background for $1.18\times$ speedup over PSRL and $1.22\times$ over Laminar.

\begin{figure*}[t]
  \centering
  \subcaptionbox{Mechanism breakdown\label{fig:eval-system-ablation-bars}}[0.426\textwidth]{%
    \includegraphics[width=\linewidth]{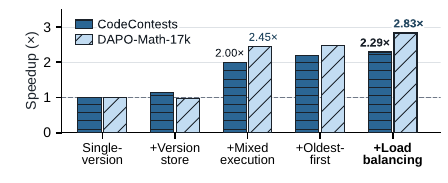}}\hfill
  \subcaptionbox{Sparse-sync isolation\label{fig:eval-sparse-isolation}}[0.244\textwidth]{%
    \includegraphics[width=\linewidth]{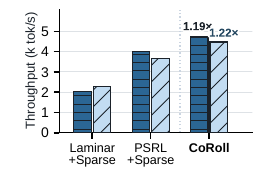}}\hfill
  \subcaptionbox{Anchor retirement\label{fig:eval-anchor-advancement}}[0.308\textwidth]{%
    \includegraphics[width=\linewidth]{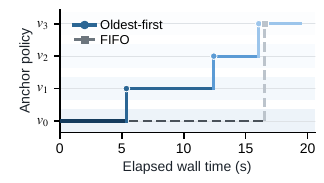}}
  \caption{4B ablations on CodeContests and DAPO-Math-17k~(a,b), where +Load
    balancing yields full \systemname{}, and anchor retirement~(c).}
  \label{fig:eval-system-ablation}
\end{figure*}

\subsection{End-to-End Convergence}
\label{sec:eval-convergence}

\paragraph{Training quality.}
\systemname{} achieves comparable training quality to policy-consistent
baselines while avoiding the degradation caused by mid-trajectory policy
switches. Because
\systemname{} reconstructs exact BF16 weights and keeps every trajectory on its
bound policy, its reward curve over the 80-update run in
Figure~\ref{fig:eval-step-to-reward} closely tracks PSRL and Laminar, reaching
$0.473$ final smoothed reward alongside $0.470$ for Laminar and $0.483$ for
PSRL. Downstream accuracy is likewise comparable: Pass@1 rises from 33.5\% to
59.5\%--62.5\% across the three policy-consistent systems on 200 held-out
DAPO-Math problems, and from 14.2\% to 46.7\% for \systemname{}, 45.8\% for
Laminar, and 45.0\% for PSRL on AIME~2024. By contrast, verl-partial
switches policies mid-trajectory 1,854 times across 1,485 trajectories, causing
smoothed reward to peak at $0.456$ before regressing to $0.440$ and capping
AIME~2024 Pass@1 at 38.3\%.

\paragraph{Time-to-reward.}
Higher rollout throughput directly shortens wall-clock training time. Excluding
checkpoint I/O in Figure~\ref{fig:eval-time-to-reward-wall}, \systemname{}
reaches verl-partial's $0.456$ peak reward in 2.46\,h versus 3.24\,h, a
24\% reduction in wall-clock time, and continues improving. Among
policy-consistent systems, \systemname{} reaches $0.47$ smoothed reward in
2.56\,h versus 2.92\,h for PSRL and 3.59\,h for Laminar, and finishes all 80
updates in 3.39\,h compared with 3.79\,h and 4.32\,h.

\paragraph{Persistence of update sparsity.}
Figure~\ref{fig:eval-conv-sparsity} tracks weight updates across all 80 steps.
Modified BF16 elements stay below 1\% from the start and decay by nearly an
order of magnitude as the policy stabilizes, keeping \systemname{}'s sync
payload, delta memory, and patching traffic tiny.

\subsection{Component-Wise Ablation}
\label{sec:eval-ablation}

\paragraph{Contribution of mixed-version execution.}
Figure~\ref{fig:eval-system-ablation-bars} breaks down \systemname{}'s speedup
over single-version rollout on CodeContests and DAPO-Math-17k. Storing
multiple versions with per-version streams raises mean decode batch from 4.8 and
3.5 to 11.7 and 8.7, yet repeated weight reads cap speedup at $1.14\times$ and
$0.98\times$. Sharing anchor-tile reads via mixed execution delivers the largest
jump to $2.00\times$ and $2.45\times$. Local oldest-first scheduling then
contributes more under CodeContests' sandbox returns from $2.00\times$ to
$2.20\times$, while inter-instance consolidation and KV migration contribute
more under DAPO-Math-17k's variable reasoning lengths from $2.48\times$ to
$2.83\times$. Together they lift fast-path steps to 64.1\% and 62.6\%, reaching
$2.29\times$ and $2.83\times$ speedup at 4.76K and 4.47K tokens/s.

\begin{figure*}[!t]
  \centering
  \subcaptionbox{Prefill overhead\label{fig:eval-prefill-sparse-update}}[0.214\textwidth]{%
    \includegraphics[width=\linewidth]{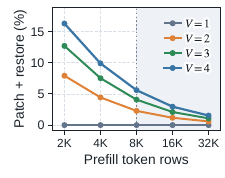}}\hfill
  \subcaptionbox{Decode speedup\label{fig:eval-kernel-speedup}}[0.214\textwidth]{%
    \includegraphics[width=\linewidth]{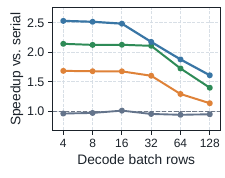}}\hfill
  \subcaptionbox{Pipeline ablation\label{fig:eval-kernel-pipeline}}[0.184\textwidth]{%
    \includegraphics[width=\linewidth]{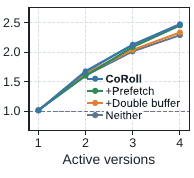}}\hfill
  \subcaptionbox{Version mix, $V=2$\label{fig:eval-kernel-mix}}[0.184\textwidth]{%
    \includegraphics[width=\linewidth]{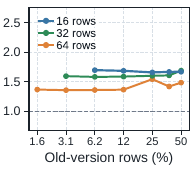}}\hfill
  \subcaptionbox{Update density, $V=4$\label{fig:eval-kernel-density}}[0.184\textwidth]{%
    \includegraphics[width=\linewidth]{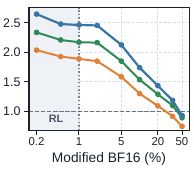}}
  \caption{Mixed-version operator microbenchmarks on Qwen3-VL-4B. The 8K budget
    is dotted in~(a) and the $<1\%$ RL zone is shaded in~(e).}
  \label{fig:eval-operators}
\end{figure*}

\paragraph{Isolating sparse weight synchronization.}
Figure~\ref{fig:eval-sparse-isolation} shows that \systemname{}'s gains go
beyond faster weight transfer. Adding background sparse sync yields 2.05K and
2.27K tokens/s for Laminar+Sparse because host relays already overlap transfer
with draining. Replacing 9.0\,GiB synchronous pulls with sparse updates lifts PSRL from 2.29K
to 3.99K tokens/s on CodeContests while keeping DAPO-Math-17k near 3.66K
tokens/s, where single-version draining already dominates. \systemname{} still
beats Laminar+Sparse by $2.33\times$ and $1.97\times$ and PSRL+Sparse by
$1.19\times$ and $1.22\times$.

\paragraph{Anchor advancement.}
Oldest-first scheduling retires old anchors up to 67.5\% sooner than FIFO
without delaying completion. Replaying a four-version multi-turn Qwen3-VL-4B
trace in Figure~\ref{fig:eval-anchor-advancement}, FIFO lets $v_0$ trajectories
returning from tool calls queue behind newer requests and holds $W_0$ until
16.5\,s, whereas oldest-first scheduling advances the anchor to $W_1$ at
5.4\,s, $W_2$ at 12.4\,s, and $W_3$ at 16.1\,s.

\begin{figure*}[t]
  \centering
  \subcaptionbox{Block DRAM reads, A6000\label{fig:eval-kernel-dram}}[0.258\textwidth]{%
    \includegraphics[width=\linewidth]{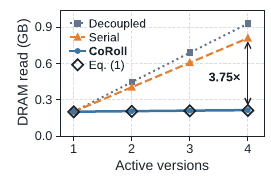}}\hfill
  \subcaptionbox{Ampere RTX A6000, $V=4$\label{fig:eval-kernel-a6000}}[0.370\textwidth]{%
    \includegraphics[width=\linewidth]{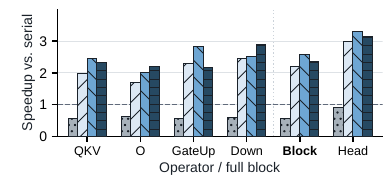}}\hfill
  \subcaptionbox{Hopper H800, $V=4$\label{fig:eval-kernel-h800}}[0.350\textwidth]{%
    \includegraphics[width=\linewidth]{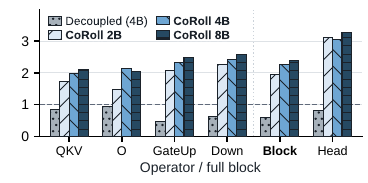}}
  \caption{Nsight Compute DRAM reads on 4B~(a) and 16-row decode speedup across
    2B--8B on Ampere A6000~(b) and Hopper H800~(c).}
  \label{fig:eval-kernel-micro}
\end{figure*}

\subsection{Mixed-Version Operator Efficiency}
\label{sec:eval-operators}

\paragraph{Stage-aware prefill and decode.}
\systemname{} uses different multi-version strategies for prefill and decoding
because global-memory patching amortizes well only when GEMMs are compute-bound.
During prefill on Qwen3-VL-4B in Figure~\ref{fig:eval-prefill-sparse-update},
applying and restoring sparse updates in global memory adds a fixed cost per
modified weight that shrinks as token rows grow, dropping from 7.9--16.3\% at
2K rows to 2.3--5.6\% at the 8K budget and under 1.5\% at 32K. In end-to-end
CodeContests runs, prefill patching accounts for less than 2\% of rollout GPU
time. During memory-bound decoding in Figure~\ref{fig:eval-kernel-speedup},
shared-memory reconstruction avoids repeated global weight loads. Across all
four 4B decoder projections, the fused kernel matches native GEMMs at $V=1$ and
delivers $1.68\times$, $2.12$--$2.14\times$, and $2.48$--$2.53\times$ speedups
for $V=2, 3, 4$ at 4--16 rows, narrowing to $1.61$--$2.18\times$ at 32--128
rows.

\paragraph{Memory traffic and on-chip pipelining.}
To verify where these decode gains originate, we profile all four 4B decoder
projections with Nsight Compute in Figure~\ref{fig:eval-kernel-dram}. As active
versions grow from $V=1$ to $V=4$, launching separate GEMMs per version raises
global DRAM reads linearly from 0.20\,GB to 0.81\,GB, whereas \systemname{}
reads the anchor once and streams compact sparse records to consume only
0.22\,GB, a $3.75\times$ reduction that matches the $3.78\times$ estimate of
Equation~\ref{eq:coroll-weight-traffic}. Turning this traffic reduction into
speedup requires hiding on-chip reconstruction. In
Figure~\ref{fig:eval-kernel-pipeline} at 16 rows, double buffering contributes
most at $V=2$ by hiding anchor-tile loads from $1.60\times$ to $1.64\times$. At
$V=4$, as warps apply more transitions per tile, intra-tile record prefetching
dominates from $2.29\times$ to $2.45\times$, and combining both reaches
$2.47\times$.

\paragraph{Generality across layers, models, and GPU architectures.}
Figures~\ref{fig:eval-kernel-a6000} and~\ref{fig:eval-kernel-h800} test whether
shared-memory reconstruction generalizes across projection shapes, model scales,
and GPU generations at 16 rows and $V=4$. The \emph{decoupled} baseline applies
prefill's global-memory patching to decoding, slowing full 4B decoder blocks to
$0.57\times$ of serial GEMMs on Ampere A6000 and $0.60\times$ on Hopper H800
due to global read-write passes and extra launches. On RTX A6000 in
Figure~\ref{fig:eval-kernel-a6000}, \systemname{} speeds up full 2B, 4B, and 8B
decoder blocks by $2.20\times$, $2.56\times$, and $2.37\times$, and reaches
$3.00$--$3.29\times$ on the LM head where updates modify 0.06\% of weights.
Figure~\ref{fig:eval-kernel-h800} confirms this trend on HBM3 H800, sustaining
$1.96$--$2.40\times$ block speedups and up to $3.27\times$ on the LM head.

\begin{figure}[!t]
  \centering
  \includegraphics[width=\columnwidth]{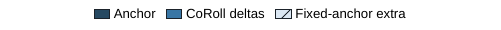}\par\vspace{1pt}
  \subcaptionbox{Weight storage, $V=1$--$8$\label{fig:eval-storage-footprint}}[0.594\columnwidth]{%
    \includegraphics[width=\linewidth]{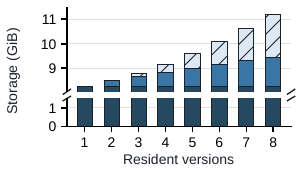}}\hfill
  \subcaptionbox{Anchor advance, $v_0\to v_1$\label{fig:eval-storage-advance}}[0.388\columnwidth]{%
    \includegraphics[width=\linewidth]{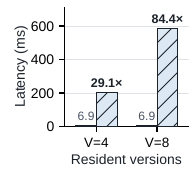}}
  \caption{GPU weight memory and $v_0\to v_1$ anchor-advance latency for
    adjacent-chain versus fixed-anchor storage on Qwen3-VL-4B.}
  \label{fig:eval-version-storage}
\end{figure}

\paragraph{Robustness and numerical fidelity.}
\systemname{} maintains these gains across skewed version mixes and higher
update densities without sacrificing weight accuracy. Sweeping the old-version
share from one straggler row, or 1.6\% at 64 rows, to 50\% at $V=2$ in
Figure~\ref{fig:eval-kernel-mix}, even a single straggler row sustains
$1.37$--$1.67\times$ speedup over two serial GEMMs, with step-ups at 25\% and
50\% where row counts align to 16-row tile groups. Sweeping modified BF16
density at $V=4$ in Figure~\ref{fig:eval-kernel-density}, speedup holds a
$1.89$--$2.65\times$ plateau across the $<1\%$ RL regime and stays above
$1.0\times$ until modified elements exceed 24\%, well above RL update
sparsity. Across all 145 linear layers of Qwen3-VL-4B, the sparse chain
reconstructs every BF16 weight snapshot with zero bit-level error. Reordered
floating-point additions in tiled Tensor Core and Split-K reductions yield a $1.5\times
10^{-3}$ mean difference in 36-layer token log-probabilities, matching the
$2.0\times 10^{-3}$ difference from varying batch size in native
cuBLAS~\cite{cublas}.

\subsection{Memory and Synchronization Overhead}
\label{sec:eval-memory}

\paragraph{Multi-version weight storage.}
Keeping multiple policy versions in GPU memory must neither crowd out the KV
cache nor stall decoding when old versions retire. Starting from an 8.27\,GiB
Qwen3-VL-4B anchor in Figure~\ref{fig:eval-storage-footprint}, \systemname{}'s
adjacent chain adds only 0.56\,GiB at $V=4$ and 1.18\,GiB at $V=8$, cutting
four-version weight memory by 73.3\% over dense copies and freeing 24.3\,GiB for
KV caches. By contrast, delta schemes over a fixed $v_0$ base accumulate updates
across steps, requiring $1.58\times$ and $2.48\times$ more delta memory at $V=4$
and $V=8$. When $v_0$ drains in Figure~\ref{fig:eval-storage-advance},
\systemname{} advances $W_0\to W_1$ in a constant 6.9\,ms at both $V=4$ and
$V=8$, whereas rebasing a fixed anchor rewrites all newer deltas on GPU and runs
$29.1\times$ and $84.4\times$ slower.

\begin{table}[!t]
  \centering
  \footnotesize
  \renewcommand{\arraystretch}{0.92}
  \setlength{\tabcolsep}{3.5pt}
  \caption{Weight sync payload, wire time, and stall on 32 GPUs (200\,Gb/s IB).}
  \label{tab:eval-param-sync}
  \begin{tabular}{@{}llrrr@{}}
    \toprule
    Model & Method & Payload & Wire (s) & Stall (s) \\
    \midrule
    4B & Global dense    & 8.99\,GiB (100\%)  & 5.48  & 5.48  \\
       & Relay (Laminar) & 8.99\,GiB (100\%)  & 3.88  & 1.26  \\
       & \systemname{} (Sparse) & 0.23\,GiB (2.6\%) & 0.05 & 0.00 \\
    \midrule
    8B & Global dense    & 16.33\,GiB (100\%) & 16.40 & 16.40 \\
       & Relay (Laminar) & 16.33\,GiB (100\%) & 5.83  & 2.20  \\
       & \systemname{} (Sparse) & 0.36\,GiB (2.2\%) & 0.07 & 0.00 \\
    \bottomrule
  \end{tabular}
\end{table}

\paragraph{Asynchronous sparse weight synchronization.}
Delivering new policy weights must also avoid stalling active rollout
instances. Table~\ref{tab:eval-param-sync} compares per-update transfer volume
and rollout stall. Global dense broadcasts stall rollout for 5.48\,s on 4B and
16.40\,s on 8B, and host-memory relays in Laminar still pause instances for
1.26--2.20\,s during weight reloads. Because \systemname{} streams six-byte
index-value pairs for modified weights in the background, each update transfers
2.2--2.6\% of dense weight bytes in 0.05--0.07\,s with 0.00\,s rollout stall.

\section{Related Work}
\label{sec:related-work}

\paragraph{RL post-training systems.}
Synchronous RL reduces rollout bubbles via GPU
multiplexing~\cite{puzzle,hybridflow,real,weave}, pipelining~\cite{rlhfuse,rlinf},
and straggler scheduling~\cite{seer,rollpacker}, yet step barriers still wait on
long tails~\cite{deepseek-r1,dapo,retool}. Asynchronous RL relies on either
partial rollout~\cite{kimi-k1.5,areal,rollart}, which switches weights in flight
and mixes policies mid-trajectory, or instance-level
updates~\cite{laminar,staleflow,dora}, which bind each instance to one policy.
\systemname{} instead executes multiple policy versions per batch while keeping
every trajectory on its bound policy.

\paragraph{LLM serving engines and weight delivery.}
Continuous batching~\cite{orca}, paged or radix KV caches~\cite{vllm,sglang},
and chunked prefill~\cite{sarathi-serve} assume fixed weights. \systemname{}
intercepts only parameterized operators and tags prefix-cache keys with versions
to preserve these mechanisms and CUDA Graphs. Fast
loaders~\cite{serverlessllm,blitzscale} and sparse RL
transfers~\cite{pulse,areal-dte} speed up overwriting one policy, whereas
\systemname{} uses RL sparsity~\cite{rl-subnetworks} for resident multi-version
inference.

\paragraph{Multi-model and compressed inference.}
Multi-LoRA engines~\cite{punica,slora,dlora} rely on low-rank adapters absent
in full-parameter RL. Full-model delta systems such as
BitDelta~\cite{bitdelta} and DeltaZip~\cite{deltazip} apply lossy compression
over a static base, which changes behavior-policy probabilities and incurs
$O(V)$ rewriting when moving the base (\S\ref{sec:eval-memory}). Single-model
sparse or lossless kernels~\cite{flash-llm,spinfer,zipserv} instead target one
static model. \systemname{} chains exact BF16 updates across a sliding window
for $O(1)$ anchor advancement and shared anchor-tile reads.

\paragraph{Scheduling and live KV migration.}
Disaggregated serving~\cite{distserve,splitwise}, KV
caching~\cite{mooncake,cachedattention,pensieve}, agent
scheduling~\cite{agentix}, and live KV migration~\cite{llumnix} assume
identical weights across replicas, restricting migration in single-version RL to
same-version subsets~\cite{laminar,staleflow,dora}. Mixed-version instances let
\systemname{} dispatch and live-migrate requests across compatible instances
(\S\ref{sec:load-balancing}) while draining older versions first
(\S\ref{sec:oldest-first}).

\section{Conclusion}
\label{sec:conclusion}
We presented \systemname{}, an asynchronous RL post-training system that
decouples trajectory-level policy consistency from single-version rollout
instances through mixed-version batching. Exploiting per-step RL update
sparsity, \systemname{} combines an adjacent sparse version chain with
oldest-first scheduling, stage-aware mixed-version inference, and
version-aware load balancing. Across math and coding workloads on 2B--8B
models and 8--64 GPUs,
\systemname{} achieves up to 2.90$\times$ and 2.53$\times$ higher throughput
than Laminar and PSRL and reaches partial rollout's peak reward in 24\% less
time without mid-trajectory policy switches.

\flushcolsend
\clearpage
\raggedcolsend
\typeout{COROLL-MAIN-PAGES: \number\numexpr\value{page}-1\relax}
\bibliographystyle{plain}
\bibliography{references}

\end{document}

%% file: algorithms/coroll-load-balance.tex
\begin{algorithm}[!t]
\caption{Trajectory Migration Selection}
\label{alg:coroll-load-balance}
\footnotesize
\algtext*{EndFor}
\begin{algorithmic}[1]
\State \textbf{if} a migration is in flight on machine $m$ \textbf{then return} $\mathsf{None}$
\If{no instance on $m$ is under KV pressure \textbf{and} a version-consolidation move $c$ exists}
  \State \Return $c$ \Comment{separate old and new versions}
\EndIf
\State $K \gets \varnothing$
\ForAll{movable $r$ on pressured $s\in m$ and compatible $d\in m\setminus\{s\}$}
  \State $(u_s,u_d)\gets(\text{blocks freed on }s,\ \text{blocks needed on }d)$
  \State \textbf{if} $N_d\ge L_d$ or $U_d<u_d$ or $F_s\ge F_d$ \textbf{then continue}
  \State $(U'_s,N'_s)\gets(U_s+u_s,N_s-1)$,\quad $(U'_d,N'_d)\gets(U_d-u_d,N_d+1)$
  \State \textbf{if} $F'_s>F'_d$ or $\Phi-\Phi'\le\epsilon$ \textbf{then continue}
  \State $B_r\gets\mathrm{KVBytes}(r),\quad q\gets(\Phi-\Phi')/(\alpha+B_r/\widehat\beta)$
  \State $K[r,s,d]\gets(\mathbf{1}_{B_r=0},q)$ \Comment{unprefilled first}
\EndFor
\State \Return $(r,s,d)$ maximizing $K[r,s,d]$ if $K\ne\varnothing$ else $\mathsf{None}$
\end{algorithmic}
\end{algorithm}